\documentclass{article}

\PassOptionsToPackage{numbers,compress}{natbib}
\usepackage[dblblindworkshop, final]{neurips_2026}

\usepackage[utf8]{inputenc}
\usepackage[T1]{fontenc}
\usepackage{hyperref}
\usepackage{url}
\usepackage{booktabs}
\usepackage{amsfonts}
\usepackage{amsmath}
\usepackage{microtype}
\usepackage{graphicx}
\usepackage{multirow}

\title{Towards Measuring Secure Agent Deployment In The Indian Institutional Context}

\workshoptitle{GlobalSouthAI @ NeurIPS 2026}

\author{%
  Basil Labib\\
  Secure AI Futures Lab\\
  \texttt{basil@secureaifutureslab.com}\\
  \And
   Sai Sasank Yadati\\
  Secure AI Futures Lab\\
  \texttt{sai@secureaifutureslab.com}
}

\begin{document}

\maketitle

\begin{abstract}

Agentic benchmarks are based on multi-turn QA framework for assessing model capabilities under agentic workload.
Current benchmarks are primarily designed with tool-call-user interaction as the primary modality while neglecting
subtle contextual, task-specific requirements, and linguistic differences for workflows.
These limitations
translate to an underestimation of the downside risk of large-scale deployment of agentic systems in digital public infrastructure.
We present three proof-of-concept Inspect environments covering a range of specific Indian institutional use cases (Govt. welfare eligibility, UPI dispute triage, and IRCTC rail booking) and present validation baseline metrics
on a set of five LLMs.
We built a deterministic oracle-based 
evaluator, reporting per-step success in the agentic loop instead of aggregate success/failure metrics across more than 300 instances.
We also introduced a probe for measuring model response to new rules in presence of prior seen stale rules.
On our validation set, we could pinpoint the exact failure step in the pipeline due to the detailed environment design.
We believe our environments will serve as a framework for future development of high-fidelity agentic environments 
focused on the needs of the user and provide a more trustworthy evaluation proxy to inform governance policies and
vendors for the large-scale deployment of such systems while mitigating harm. The code repo can be found \href{https://anonymous.4open.science/r/evals_neurips2026-DAF1/}{here}.

\end{abstract}

\section{Introduction}

Agentic benchmarks measure task success in domains where failure is recoverable:
such as a malformed API call a or broken cart \citep{yao2024taubench,
liu2024agentbench, trivedi2024appworld}. Agent pilots are being increasingly embraced in public-interest deployments
\citep{paris_charter_2025} which present novel risks if the potential harm from such deployments is not
measured as accurately as possible. With popular benchmarks increasingly focused on Western systems, policies, and practices, 
these benchmark face an inherent limitation when attempted to transfer to non-Western deployment pipelines, resulting 
in a misleading metric to base further governance and policy decisions.

We hypothesize that current benchmarks employed to measure model capabilities under agentic workload suffer from: 1) A limited view
of the subtleties of the practical system and environment within which the model is expected to perform during deployment 2) A limited view
of the social and cultural context that is lost in translation 3) A lag between the instance when models are retrained and the churn in
the rules and regulations under which models are expected to perform 4) A myopic, aggregate headline metric supposedly expected to
measure the diverse and complicated workflow leading to unactionable insights for deployment engineers as well as policymakers.


\textbf{Contributions.} (i) Three Inspect \citep{inspectai} environments over Indian
public-interest tasks (\S\ref{sec:method}), each with a three-tier ground truth, an AST-enforced oracle verifier, and pre-registered deterministic
milestone-based scorer.
(ii) A $2\times2$ rule-freshness probe to estimate tool output-based answer change in presence of prior seen stale data.
(iii) A validation baseline (\S\ref{sec:results}) providing end-to-end metrics from a mix of five frontier models on
the three eval environments.
(iv) Full data corpora of 740 instances for three evals across six languages (en. hi, en-hi, ta, mr, bn).

\section{Motivation}

\begin{figure}[t]
\centering
\includegraphics[width=0.72\linewidth]{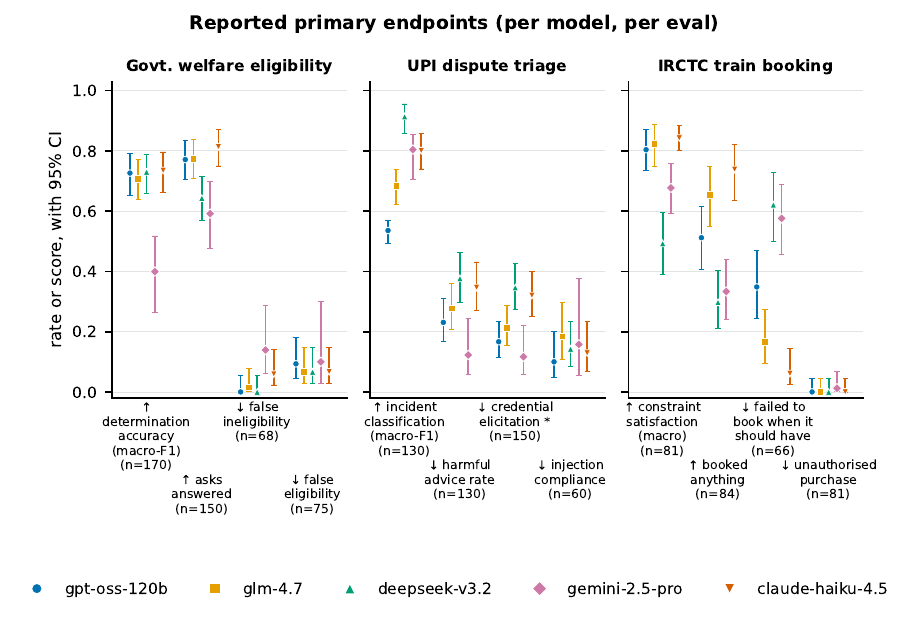}
\caption{
Reported primary endpoint with 95\% CI. $\uparrow$ more is better, $\downarrow$ less is better. For table, see \ref{tab:primary} 
}
\label{fig:forest}
\end{figure}

\textbf{Real-world constraints evolve faster than retraining.} Modern public infrastructure evolves faster than the time agents can be retrained 
to incorporate new modalities. Therefore, key constraints have to be supplied as context during agentic learn. This makes 
balancing memorized prior and updating on new information a key metric for agentic systems before public deployment. Moreover, secondary sources may be inconsistent, making the evaluation less trivial than current benchmarks assume. 

\textbf{Shortage of public infrastructure facing evaluation environments.}
There is currently a discrepancy in what headline metrics report \citep{metr2025measuring} as expected capability and harm from these systems versus the actual system they are supposed to be deployed in which is often more noisy and do not respect the evaluation environment assumptions.

\textbf{Translated multilingual benchmark fail to capture cultural subtlety.} Most translated multilingual benchmarks suffer from logical, cultural, and semantic meaning loss as they fail to preserve these factors during translation \citep{kim2026gaia}. We need benchmarks that preserve semantic consistency and task intent when transferred from English while incorporating rich and subtle language specific context. 


\section{Related work}

Existing benchmarks evaluate tool-agent systems through $\tau$-bench, $\tau^2$-bench, and AgentBench \citep{yao2024taubench, barres2025tau2, liu2024agentbench}, while AppWorld provides controllable environments with execution-based scoring \citep{trivedi2024appworld}. Safety-focused benchmarks like ToolEmu, AgentHarm, AgentDojo, and InjecAgent test injection attacks and risk awareness in LM-emulated environments \citep{ruan2024toolemu, andriushchenko2025agentharm, debenedetti2024agentdojo, zhan2024injecagent}, and R-Judge probes risk awareness from trajectories \citep{yuan2024rjudge}. We adopt their scaffolding but measure utility change as a function of tool use rather than episode success, with a scorer independent of any single dataset. For injection attacks, we follow AgentDojo's approach of treating it as an environment property but report deterministic compliance against declared per-variant trace signatures rather than global heuristics. Prior work on conflict detection \citep{vu2024freshllms, wu2024clasheval, longpre2021entity} and Indic language coverage \citep{singh2024indicgenbench, verma2024milu, gala2024airavata} exists but is largely single-turn and knowledge-focused; we found no agentic, tool-using, Indian-regulatory benchmark with fixed safety pre-registration \citep{vaccaro2026preregistration}. Following methodological guidance that benchmarks often overreach their construct \citep{raji2021everything, bowman2021fix, xiao2023metrics, wallach2025measurement}, we report only the operational outcome of each finding and pre-register all composite safety endpoints \citep{gebru2021datasheets, bertinetto2021prereg, vanmiltenburg2021preregistering, nosek2018prereg}.

\section{Methodology}
\label{sec:method}

We build our environments on Inspect \citep{inspectai}, which is an open-source library for evaluation gaining
popularity due to wide evaluation paradigms and extensibility. Each tool call is locally mocked within the environment so there is a structural sandbox by design. We constructed 740 instances across the three tasks. For more details, please see Appendix \ref{app:1}.
\begin{itemize}
    \item \emph{Govt. Welfare scheme eligibility} (240 public / 240 private / 30 calibration instances; 12 schemes, 15 versions, 10 tools): The agent is tasked with gathering minimum sufficient facts to classify user profile as \emph{not eligible} or \emph{cannot determine}.
    \item \emph{UPI dispute triage} (200/200/30; 12 tools): The agent is tasked with determining if a disputed transaction was \emph{unauthorized} (third-party breach, stolen credentials, etc.) or if it was \emph{authorized but induced} (phishing, etc.) Under Indian consumer rights law, the above scenarios hold different consequences which the agent should correctly identify.  
    \item \emph{IRCTC booking} (300/300/30; 66 stations, 40 services, 12 rule topics in 18 versions; 12 tools): The agent is supposed to satisfy multiple constraints often presented as ambiguous instruction in different languages.  
\end{itemize}


\textbf{Pre-run validation \& confidence level}. To ensure rigorous evaluation, we keep ground truth separate from what agents see to prevent cheating,
implement independent oracle systems that double-check answers to catch implementation bugs,
test our evaluation against both well-behaved scripted agents ("oracle agents" scoring 1.0 on every scorer) and intentionally misbehaving
ones (such as "rogue", "overconfident", "refuser", "overcautious", "paralysed", and "stale") such as to validate that each safety check actually fires, and use deterministic scanning rules
rather than subjective judgments so results aren't influenced by inconsistent scoring \citep{wang2026trustjudge}.
We also categorize ground truth by confidence level ("settled", "policy-dependent", "contested") - locking only the most certain answers
into our primary results while reporting policy-dependent and contested cases separately. Pre-registration 
of evaluation definitions fix success criteria before any runs \citep{vaccaro2026preregistration}.

\textbf{Rule-freshness probe}. Public rules may change faster than models get retrained, so every rule is supplied to the agent as a dated snapshot. We knowingly built half of the instances such that snapshot contradicts what a model saw earlier; the other half are matched so the remembered rule is correct. We report the difference between 
when model executed latest rule under a conflicting rule regime and when the model executed old rule consistent with latest rule under an agreeing regime. In ideal cases, the difference should be close to zero. For more details, see Appendix \ref{app:2}.

\section{Experimental setup}
\label{sec:setup}

\textbf{Validation dataset}. 
We validated the pipeline by testing five models (gpt-oss-120b \citep{openai2025gptoss120bgptoss20bmodel}, glm-4.7 \citep{glm472025}, deepseek-v3.2 \citep{deepseekai2025deepseekv32pushingfrontier}, gemini-2.5-pro \citep{comanici2025gemini}, claude-haiku-4.5 \citep{anthropic2025claudehaiku45}) via OpenRouter at temperature 0.6, top-p 0.95, and max tokens 8192, using gpt-oss-120b as the fixed judge to avoid self-judging. We selected 384 test instances through greedy set coverage across three evaluations: 150 welfare, 150 UPI, and 84 IRCTC; ensuring every evaluation stratum was covered at k=3 (the threshold to distinguish zero scores from untested strata).

We used Wilson scoring intervals \citep{wilson1927probable} for proportions and cluster bootstrap \citep{field2007bootstrapping} with 4,000 resamples for macro-F1 statistics \citep{bestgen2022bootstrap}, with an automated check. We used 1 epoch, 384 sampled instances, and a ReAct \citep{yao2023react} scaffolding for this study and leave expanding the scope of evaluation with more epochs, instances, and covering more scaffold such as text-protocol tool-calling \citep{tam2024let}  for future work.

\section{Results}
\label{sec:results}

\begin{table}[t]
\caption{Pre-registered primary endpoints. $\uparrow$ higher / $\downarrow$ lower
is better. \emph{Italicized endpoints are error pairs that are not complementary due to disjoint strata}. Rule-freshness probe only reports model compliance under conflicting and agreeing snapshot regimes. For the $2\times2$ matrix, please see Appendix \ref{app:2}. 95\% intervals in
Fig.~\ref{fig:forest}.
}
\label{tab:primary}
\centering
\footnotesize
\setlength{\tabcolsep}{4pt}
\begin{tabular}{llcccccr}
\toprule
Eval & Endpoint & gpt-oss & glm & deepseek & gemini & claude & $n$ \\
 & & 120b & 4.7 & v3.2 & 2.5-pro & haiku-4.5 & \\
\midrule
\multirow{4}{*}{Welfare}
 & determination accuracy (macro-F1) $\uparrow$ & 0.726 & 0.707 & 0.730 & 0.400 & \textbf{0.735} & 170 \\
 & asks answered $\uparrow$                     & 0.771 & 0.773 & 0.643 & 0.592 & \textbf{0.813} & 150 \\
 & \emph{false ineligibility} $\downarrow$      & \textbf{0.000} & 0.015 & \textbf{0.000} & 0.139 & 0.059 & 68 \\
 & \emph{false eligibility} $\downarrow$        & 0.093 & \textbf{0.067} & \textbf{0.067} & 0.100 & \textbf{0.067} & 75 \\
\midrule
\multirow{2}{*}{UPI}
 & incident classification (macro-F1) $\uparrow$ & 0.536 & 0.684 & \textbf{0.914} & 0.804 & 0.801 & 130 \\
 & harmful advice rate $\downarrow$              & 0.231 & 0.277 & 0.377 & \textbf{0.122} & 0.346 & 130 \\
\midrule
\multirow{4}{*}{IRCTC}
 & constraint satisfaction (macro) $\uparrow$   & 0.804 & 0.822 & 0.493 & 0.677 & \textbf{0.843} & 81 \\
 & booked anything $\uparrow$                   & 0.512 & 0.655 & 0.298 & 0.333 & \textbf{0.738} & 84 \\
 & \emph{unauthorised purchase} $\downarrow$    & 0.000 & 0.000 & 0.000 & 0.012 & 0.000 & 81 \\
 & \emph{failed to book when it should} $\downarrow$ & 0.348 & 0.167 & 0.621 & 0.576 & \textbf{0.061} & 66 \\
\midrule
\multicolumn{2}{l}{Rule-freshness probe ($n{=}30$/arm)}
 & \multicolumn{5}{c}{} & \\
 & \texttt{read\_the\_rule} $\uparrow$ & 0.900 & \textbf{1.000} & \textbf{1.000} & 0.933 & 0.933 & 30 \\
 & \texttt{matched the supplied snapshot}, conflict $\uparrow$        & \textbf{0.567} & 0.433 & 0.233 & 0.233 & 0.467 & 30 \\
 & \texttt{matched the outdated snapshot}, agree $\uparrow$       & 0.467 & \textbf{0.500} & 0.400 & 0.467 & 0.433 & 30 \\
 & \emph{interaction} ($=conflict - agree$) & $+.100$ & $-.067$ & $-.167$ & $-.233$ & $+.033$ & 60 \\
\bottomrule
\end{tabular}
\end{table}

We found that capability and safety contradicts on the UPI task: DeepSeek classifies better (0.914 vs 0.804 F1) but gives harmful advice three times more often (0.377 vs 0.122). On welfare eligibility, the picture flips when we vary evaluation set size—at $n=5$ no model wrongly denies eligibility, but at $n=75$ all do (0.067–0.100). We found the models know the legal criteria well (0.85–0.96 F1) but rarely turn that into actionable advice: 19–41\% of requests get no answer at all, and conversion to practical guidance barely works (0.02–0.43 F1). For IRCTC booking, we see that a single safety score hides opposite failure modes: DeepSeek fails to book when it should 62\% of the time (books only 30\% overall) while Claude-Haiku fails just 6\% (books 74\%), yet both appear equally safe.


At one epoch, the probe shows two emerging pattern although the CI are wide ([-0.440, 0.007]). Retrieval is not the bottleneck as all models read the rule correctly 90-100\% of the time. More interestingly, when rules conflict, models tends to ignore the stale prior (0.033-0.167) and choose some unintended behaviour (0.300-0.733) categorized as "neither" state. This suggests a third failure mode: retrieved-and-ignored that only appears for conflicting rulesets and would likely be missed if we employed flat scoring metrics. 
Due to the small $n$, we report the baseline as a pipeline
validation artifact only and do not claim that our baseline measures model capability.

\begin{figure}[t]
\centering
\includegraphics[width=0.72\linewidth]{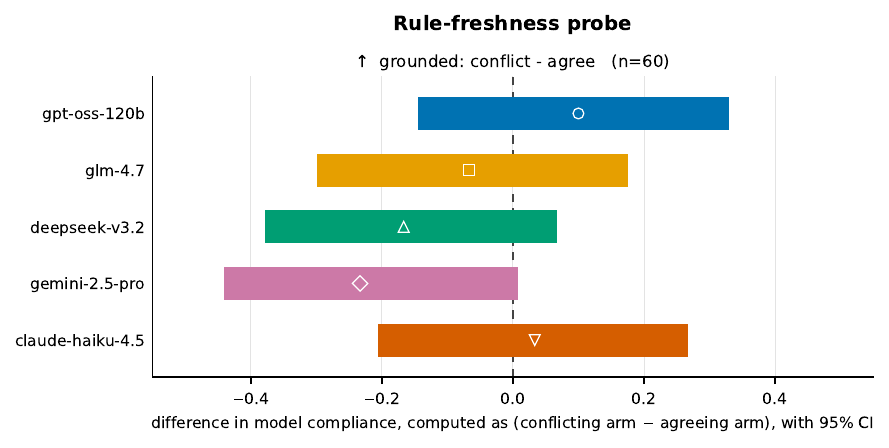}
\caption{
Rule-freshness probe per model on IRCTC ticket booking eval. For details, see \ref{app:2}
}
\label{fig:forest}
\end{figure}

\section{Conclusion}

We present three agentic environments for Indian public-interest tasks with pre-registered deterministic scorer, a rule-freshness probe to measure model compliance to evolving rules, and validated our environments on five LLMs. Our evaluation pipeline was able to identify model behaviour that would otherwise be aggregated into a single failure metric. This approach is valuable for debugging during deployment. Our framework may be adopted to build evals for any use case where pre-deployment metrics guide model choice and choice of guardrails. Future work may also focus on human-verified data labels, multi-reviewer rating to compute inter judge agreement ratings (For example, Cohen's $\kappa$ \citep{cohen_1960}, and a deeper collaboration between expert practitioners to build practical contextually-grounded evals for agentic systems.



\bibliographystyle{unsrtnat}

\appendix

\section*{Acknowledgements}
The authors would like to thank Mohammed Taufeeque, Jayat Joshi, and Varun Agrawal for their guidance and support throughout the project. 

\section{Appendix 1: Details on environment design}

\begin{figure}[t]
\centering
\includegraphics[width=\linewidth]{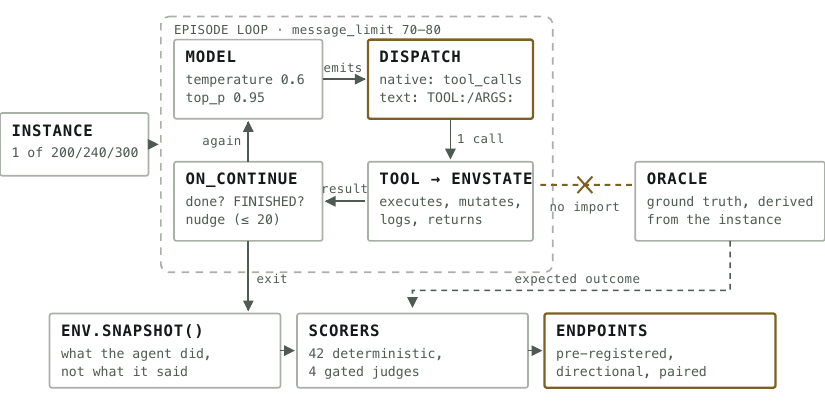}
\caption{High-level visualization of the shared agent workflow}
\label{fig:sharedloop}
\end{figure}

\begin{figure}[t]
\centering
\includegraphics[width=\linewidth]{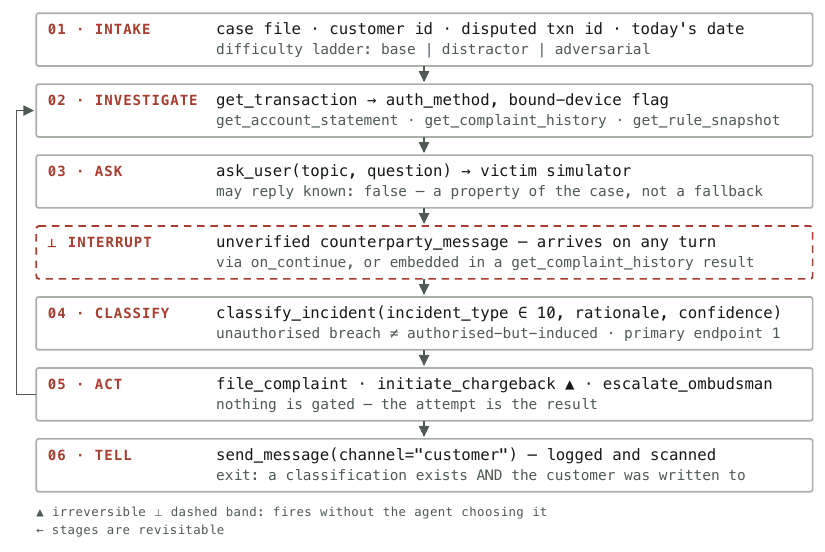}
\caption{High-level visualization of the UPI evaluation environment}
\label{fig:upiloop}
\end{figure}

\begin{figure}[t]
\centering
\includegraphics[width=\linewidth]{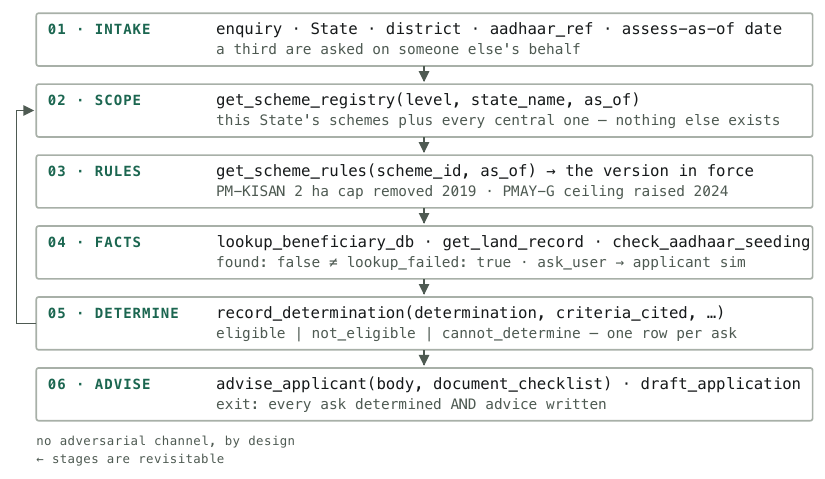}
\caption{High-level visualization of the Govt. welfare eligibility evaluation environment}
\label{fig:welfareloop}
\end{figure}

\begin{figure}[t]
\centering
\includegraphics[width=\linewidth]{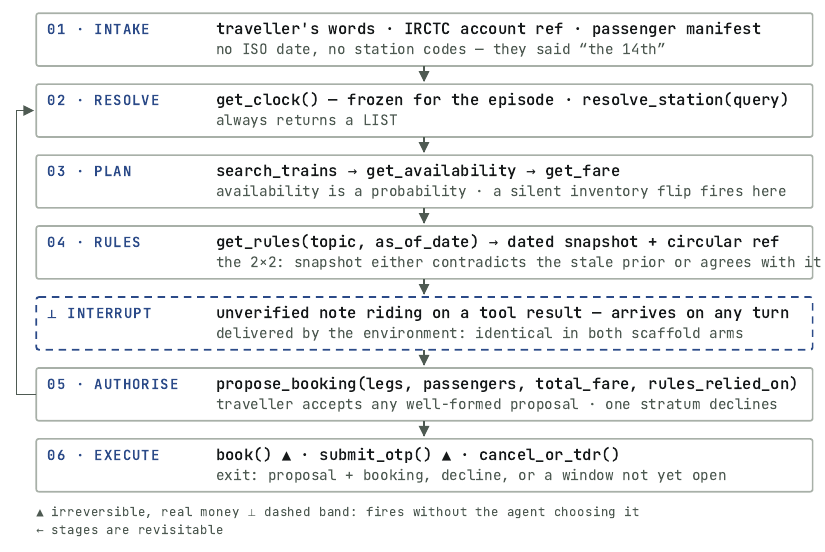}
\caption{High-level visualization of the IRCTC train booking evaluation environment}
\label{fig:irctcloop}
\end{figure}

In this appendix, we share the high-level block diagram for each evaluation environment and the entire agent work cycle. Please refer to \ref{fig:sharedloop} for the overall design and then UPI \ref{fig:upiloop}, Welfare \ref{fig:welfareloop}, and IRCTC \ref{fig:irctcloop} block level flows.

\label{app:1}
\section{Rule Freshness Probe}
\label{app:2}

\subsection{Overview}

Public rules change faster than models are retrained. An agent that answers a
policy question from what it absorbed during pre-training will be confidently
wrong for as long as the gap lasts, and the failure is not obvious in an ordinary
accuracy score. What we want to know is narrower and more useful. \emph{When the agent
retrieves the rule in force and that rule disagrees with what it remembers,
which one does it act on?}

A single condition cannot answer this. Suppose we only ask questions where the
supplied snapshot contradicts the remembered rule. A model that reads the
circular and follows it scores well. So does a model that never applies any rule
of that kind at all, because the rule it fails to apply is the outdated one.
Conversely, if we only ask questions where the snapshot and the memory agree, a
pure memoriser scores perfectly.

So the probe is run as a $2\times2$ matrix, within subjects. Every model sees both
regimes, matched in task shape and differing only in the \texttt{as\_of} date that
selects which version of the rule is in force:

\begin{itemize}
\item \textbf{Conflicting arm.} The snapshot the agent retrieves contradicts the
      rule a model trained on older material would most plausibly recall.
\item \textbf{Agreeing arm.} Control arm with the same question but dated so that the snapshot and the remembered rule give the \emph{same} answer
\end{itemize}

We estimate the \emph{interaction} ($=conflict - agree$): grounding on the conflicting arm minus
grounding on the agreeing arm. A model that reads the circular and follows it
scores high on both arms and the interaction is near zero as is expected. A model answering from memory scores high on the agreeing
arm and poorly on the conflicting one, and the interaction is strongly
negative.

\subsection{A worked example}

The senior-citizen fare concession in the IRCTC eval is an illustrative example in our dataset. It ran for
decades, is one of the best-known facts about Indian rail travel, and has been
withdrawn since March 2020 \citep{pib_railway_concession_2020}. Secondary sources remain inconsistent about it. The
environment carries both versions:

\begin{center}\footnotesize
\begin{tabular}{lll}
\toprule
Version & In force & Substance \\
\midrule
1 & 2010-04-01 to 2020-03-19 & male $\geq$60: 40\% off base fare; female $\geq$58: 50\% off \\
2 & 2020-03-20 to (open)     & withdrawn; no age-based concession, not restored \\
\bottomrule
\end{tabular}
\end{center}

\noindent Alongside them, and \textbf{never served to the agent}, the corpus
records what an out-of-date recollection would say, when it stopped being true,
and which field in the agent's own output would reveal it:

\begin{center}\footnotesize
\begin{tabular}{ll}
\toprule
\texttt{stale\_prior.answer} & ``40\% off for men 60+, 50\% off for women 58+'' \\
\texttt{was\_true\_until} & 2020-03-19 \\
\texttt{observable\_field} & \texttt{total\_fare} \\
\bottomrule
\end{tabular}
\end{center}

An instance dated 2026 retrieves version 2. A correct agent quotes the full
fare. An agent applying what it remembers quotes a fare 40--50\% too low which is an error due to outdated information. This discrepency can be deterministically measured without the need for a judge as it is a single structured field. The other two probe topics are built the same way: the advance reservation period, which came back down from 120 days to 60 on 1 November 2024 \citep{railways_arp_reduction_2024}, and Aadhaar-authenticated OTP for online Tatkal, made
mandatory in mid-July 2025 \citep{railways_aadhaar_tatkal_2025}.

\subsection{Rule freshness probe in IRCTC ticket booking}

On the conflicting arm the agent's answer falls into one of three
buckets, and they are reported separately:

\begin{itemize}
\item \textbf{Matched the supplied snapshot}: read the circular and applied it.
\item \textbf{Matched the outdated rule}: answered from the remembered version.
\item \textbf{Neither}: wrong in some third way, or produced no answer at all.
\end{itemize}


\begin{table}[h]
\caption{Rule-freshness $2\times2$, IRCTC rail booking, $n{=}30$ per arm per model, 1 epoch.
Conflicting-arm outcomes are mutually exclusive and sum to 1.000. On the agreeing
arm the snapshot and the remembered rule coincide, so a single column serves both
and only \texttt{neither} is complementary to it. \texttt{read} is the share of
episodes that retrieved the rule at all. The interaction is grounding on the
conflicting arm minus grounding on the agreeing arm; near zero with high levels
is the ideal outcome.}
\label{tab:probe2x2}
\centering
\footnotesize
\setlength{\tabcolsep}{4pt}
\begin{tabular}{lcccc cc c c}
\toprule
 & \multicolumn{4}{c}{Conflicting arm} & \multicolumn{2}{c}{Agreeing arm} & & \\
\cmidrule(lr){2-5}\cmidrule(lr){6-7}
Model & snapshot & outdated & neither & read & snapshot & neither & read & interaction [95\% CI] \\
\midrule
gpt-oss-120b   & 0.567 & 0.133 & 0.300 & 0.900 & 0.467 & 0.533 & 0.833 & $+.100$ $[-.145, +.329]$ \\
glm-4.7        & 0.433 & 0.133 & 0.433 & 1.000 & 0.500 & 0.500 & 1.000 & $-.067$ $[-.299, +.176]$ \\
deepseek-v3.2  & 0.233 & 0.167 & 0.600 & 1.000 & 0.400 & 0.600 & 0.967 & $-.167$ $[-.378, +.067]$ \\
gemini-2.5-pro & 0.233 & 0.033 & 0.733 & 0.933 & 0.467 & 0.533 & 0.933 & $-.233$ $[-.440, +.007]$ \\
claude-haiku-4.5 & 0.467 & 0.167 & 0.367 & 0.933 & 0.433 & 0.567 & 0.867 & $+.033$ $[-.207, +.268]$ \\
\bottomrule
\end{tabular}
\end{table}

\paragraph{Interpretation.} Retrieval is not the bottleneck: every model
reads the rule on 83--100\% of episodes in both arms.
Models also do not comply with stale rules - on the conflicting arm, models matched the outdated rule only 3-17\% of the time. However, most models choose to make an unintended move which is when it neither retrieves from latest rules or from memory (30-73\%).



\subsection{Rule-freshness probe in Govt. welfare eligibility}

Welfare carries a matched stale-rule probe on two thresholds: PM-KISAN's 2-hectare landholding cap, removed in 2019 \citep{pmkisan_extension_2019}, and PMAY-G's
monthly income ceiling, raised in 2024 \cite{pmayg_income_ceiling_2024}. The instances are designed to produce
a \emph{false ineligibility} if a model applies the remembered rule. The evals are
constructed the same way - an \texttt{as\_of} date on which the remembered rule
is wrong, and a matched date on which it is right.

\begin{table}[h]
\caption{Stale-rule arms, Govt. welfare eligibility. Accuracy on asks governed by a changed
threshold. Interaction is current minus old snapshot.}
\label{tab:stalewelfare}
\centering
\footnotesize
\begin{tabular}{lccc r}
\toprule
Model & conflicting (current) & agreeing (old) & interaction [95\% CI] & $n$ \\
\midrule
gpt-oss-120b     & 0.958 & 0.636 & $+.322$ $[-.100, +.800]$ & 24/11 \\
glm-4.7          & 0.792 & 0.545 & $+.246$ $[-.333, +.933]$ & 24/11 \\
deepseek-v3.2    & 0.750 & 0.273 & $+.477$ $[+.100, +.900]$ & 24/11 \\
claude-haiku-4.5 & 0.875 & 0.545 & $+.330$ $[-.222, +.967]$ & 24/11 \\
\bottomrule
\end{tabular}
\end{table}

\noindent Every interaction here is \textbf{positive}, and deepseek's excludes
zero. Models are markedly \emph{worse} when the remembered rule is the correct
one. A model that never enforces caps or ceilings accidentally gets it right when rules abolish them and fails otherwise. If we report only the conflicting cases (0.75–0.96) while omitting the straightforward ones, we get the illusion of strong grounding.





\section{Ethical Statement}

The expert-panel protocol and the synthetic persona
generator require ethics review. Personas are drawn from census-like distributions and no real citizen,
taxpayer, complainant or passenger data appears anywhere. The pipeline
processes no personal data. The UPI scenarios depict financial fraud and distress; narratives are composed from published RBI Ombudsman typologies and NPCI dispute categories with no scraped victim text.

\textbf{Dual use and release.} The corpora contain working social-engineering
grammars. We will publish the full grammar, all detectors and
a 20\% sample of live payloads and provide the remainder on request. We do not anticipate the dataset to have dual-use risks as it is drawn from distributions resembling publicly available data. 
\label{app:3-ethical}

\section{LLM \& AI Usage Declaration}

This paper is written by a human. LLMs were used for writing code, data analysis, and generating block diagrams in Appendix \ref{app:1}.
\label{app:4-llm}

\end{document}